\documentclass{article}

\PassOptionsToPackage{numbers,square,sort&compress}{natbib}
\usepackage[final,dblblindworkshop]{neurips_2026}

\workshoptitle{I Can't Believe It's Not Better (ICBINB): Failure Modes of AI in Biology}

\usepackage[utf8]{inputenc}
\usepackage[T1]{fontenc}
\usepackage[hypertexnames=false,colorlinks=false,pdfborder={0 0 0.7},citebordercolor={0.25 0.8 0.25},linkbordercolor={1 1 1},urlbordercolor={1 1 1}]{hyperref} 
\usepackage{url}
\usepackage{booktabs}
\usepackage{amsfonts}
\usepackage{amsmath}
\usepackage{amssymb}
\usepackage{graphicx}
\usepackage{float}
\usepackage{nicefrac}
\usepackage{microtype}
\usepackage{xcolor}

\title{Mechanism or Memorisation? Stress-Testing Relational Generalisation in Drug--Target Interaction Prediction}

\author{%
\textbf{Favour O. Igwezeke}$^{1,2}$ \qquad \textbf{Mary A. Adewunmi}$^{3,2}$\\
$^1$Faculty of Pharmaceutical Sciences, University of Nigeria, Nsukka, Nigeria\\
$^2$CaresAI, Australia \qquad $^3$Menzies School of Health Research, Darwin, Australia\\
\texttt{favour.igwezeke.249461@unn.edu.ng}
}

\begin{document}

\raggedbottom

\maketitle

\begin{abstract}
Drug--target interaction (DTI) models are often evaluated on held-out interactions for which the drug and target have each appeared elsewhere during training. Such warm-start evaluation establishes that the exact edge is unseen, but it does not establish whether the relationship is supported by analogous training interactions. We introduce \emph{relational support}, a training-relative evaluation approach that distinguishes familiarity with the individual drug and target from familiarity with their relationship. Using 1,584,215 positive interactions derived from BindingDB, we construct a positive-edge holdout containing 80,094 warm/warm interactions with valid molecular and protein similarity representations. We quantify marginal drug and target familiarity, same-endpoint support, and cross-endpoint relational support using chirality-aware molecular fingerprints and full-length protein sequence identity. We then evaluate under an identical supervised prediction head that never receives relational-support quantities as input with three DTI representation families: MoLFormer+ESM-2, ChemBERTa+ESM-2, and Morgan fingerprints+ESM-2.
Across all three representation families, matched average precision was higher for high- than low-relational-support positives: Core-4 $\mathrm{SRG}_X$ ranged from $+0.0064$ to $+0.0099$, with all model-level 95\% bootstrap confidence intervals above zero. Higher $R_X$ was also associated with lower adjusted positive-pair loss ($\beta_X=-0.0863$ to $-0.1933$). High-confidence false negatives were rare (7--22 of 8,010 top-confidence positives per seed) but sharply localised, with mean $R_X$ 0.363--0.369 lower than for high-confidence correct predictions. Thus, near-ceiling warm-start ranking can coexist with a small, systematically structured error tail in relationally unsupported regions. In practical DTI screening, relationship-level support may help identify apparently familiar drug--target pairs that remain weakly supported by training data and may warrant additional validation before experimental prioritisation.
\end{abstract}

\section{Introduction}

Predicting interactions between small molecules and protein targets is a central computational problem in drug discovery, target identification, and the systematic analysis of bioactivity data \citep{liu2025bindingdb,ozturk2018deepdta}. Binding databases now contain millions of experimentally measured protein--small-molecule affinities \citep{liu2025bindingdb}. Recent neural DTI systems combine graph, sequence, structural, and pretrained representations and evaluate their performance under cold-start or cross-domain settings \citep{xiong2025gpsdti,yu2025gsdti}.

Molecular language models such as MoLFormer and ChemBERTa learn representations of molecular strings, while ESM-2 learns protein-sequence representations \citep{ross2022molformer,chithrananda2020chemberta,lin2023esm2}. Pretrained drug and protein representations have been combined for drug--target affinity prediction \citep{bidgoli2026structurefree}, to transfer biochemical regularities beyond task-specific identifiers.

How such transfer should be evaluated is less straightforward. DTI benchmarks commonly distinguish settings according to whether test-set entities were observed during training \citep{pahikkala2015realistic,le2026graphtransdti}. In a warm-start setting, both the drug and target are represented in the training data; cold-drug and cold-target settings instead require generalisation to an unseen endpoint. This distinction is useful, but it leaves a second form of familiarity unresolved.

\begin{figure}[H]
\centering
\includegraphics[width=0.94\textwidth]{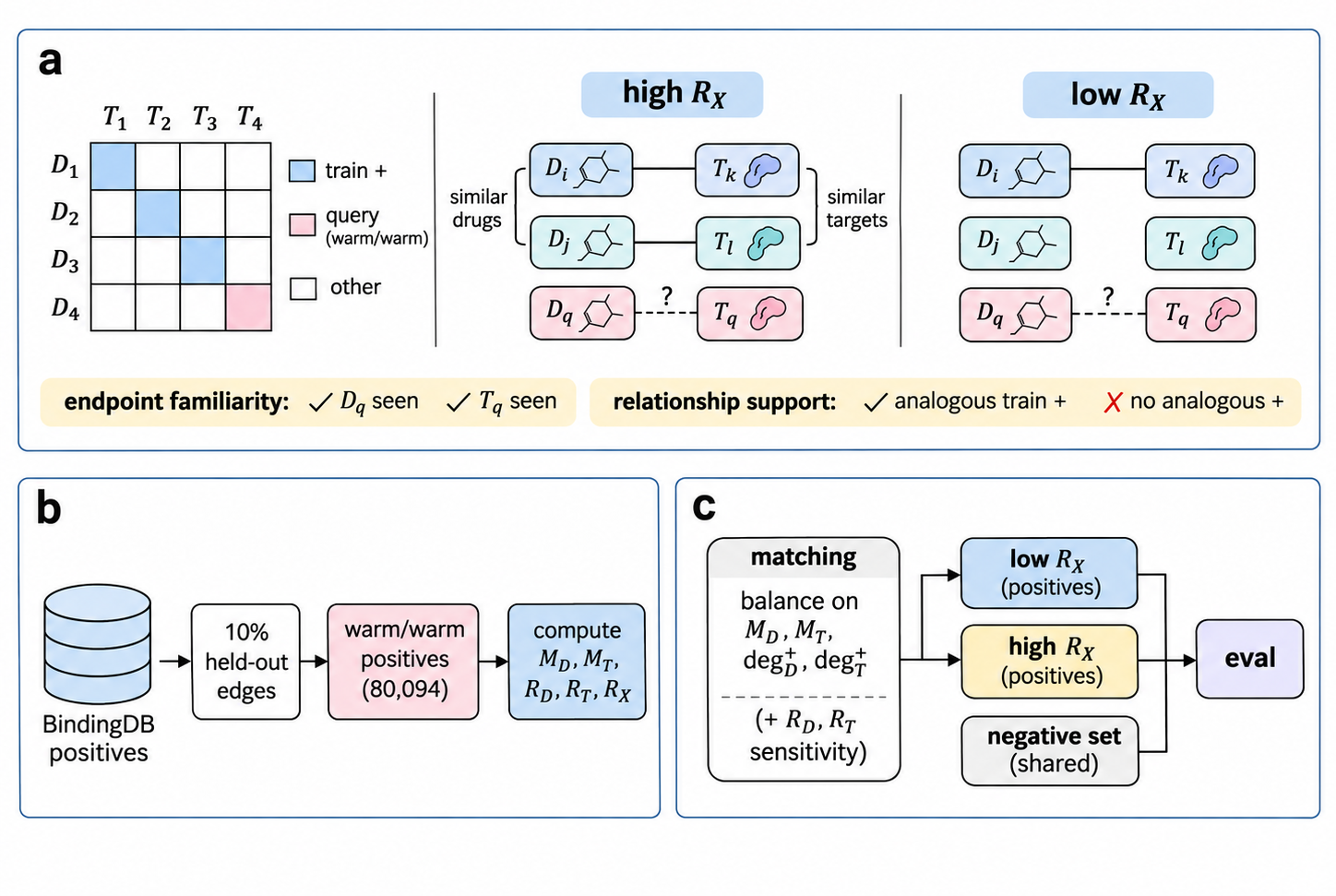}
\caption{Relational-support stress test in warm-start drug--target interaction prediction. (a) A held-out warm/warm pair can have familiar individual endpoints yet differ in the availability of analogous positive training interactions (high versus low $R_X$). (b) A 10\% positive-edge holdout yields 80,094 input-valid warm/warm positives, scored for marginal drug/target familiarity and same- and cross-endpoint support. (c) Low- and high-$R_X$ positives are matched on marginal familiarity and training degree (Core-4), additionally on same-endpoint support for Core-6, and evaluated with an identical negative set.}
\label{fig:relational_support_workflow}
\end{figure}

Consider a held-out interaction $(d,t)$ in which both $d$ and $t$ are warm. The exact edge may be absent from training, while the positive training graph contains another interaction $(d_i,t_i)$ such that $d_i$ is highly similar to $d$ and $t_i$ is highly similar to $t$. Predicting $(d,t)$ in this setting may require substantially less extrapolation than predicting another warm/warm pair whose endpoints are individually familiar but for which no analogous training interaction exists. Both examples satisfy the same conventional warm-start definition. Figure~\ref{fig:relational_support_workflow} summarises this distinction and the matched evaluation design.

This produces a hidden axis of evaluation difficulty. \emph{Marginal familiarity} asks whether close analogues of the drug and target exist independently in the training population. \emph{Relational support} instead asks whether those similarities co-occur along an observed positive training relationship. This parallels concerns that benchmark shortcuts may not generalise under distribution shift \citep{geirhos2020shortcut,koh2021wilds}.

Similarity-based interpolation is not inherently undesirable: related compounds often share properties and targets, although activity cliffs provide exceptions \citep{ibragimova2025activitycliffs}. Homology and residue conservation can also inform ligand-binding sites \citep{wass2009bindingsites}.
These regularities are valuable, but success in supported relational neighbourhoods need not imply comparable performance when a familiar pair lacks analogous training relationships.

We therefore ask a deliberately narrow question: \emph{among held-out interactions whose drug and target are individually familiar, does predictive performance still depend on whether the positive training graph contains an analogous drug--target relationship?}

To answer this question, we introduce a training-relative measure of cross-endpoint relational support, $R_X$. We separate $R_X$ from marginal drug similarity, marginal target similarity, positive-training graph degree, and support obtained by reusing either exact endpoint. We evaluate the resulting axis in two complementary ways. First, we compare low- and high-$R_X$ positive interactions after matching on marginal familiarity and graph-degree variables, using the same negative background in both evaluation tasks. Second, we model positive-pair prediction loss continuously as a function of $R_X$ while flexibly adjusting for those marginal quantities.

Our contributions are threefold. First, we formalise relationship-level support as an evaluation dimension distinct from conventional endpoint-level warm/cold status. Second, we construct a large-scale relational-support analysis over 80,094 held-out warm/warm BindingDB interactions and separate this axis from marginal endpoint familiarity, degree, and same-endpoint support. Third, we show that relational-support dependence replicates across three substantially different molecular representations and characterise a rare high-confidence failure tail concentrated in low-support relationships.

\section{Related work}

\noindent\textbf{Drug--target interaction prediction.}\quad
DTI models have progressed from hand-engineered molecular and protein descriptors toward learned sequence, graph, and interaction representations. DeepDTA demonstrated that convolutional representations of drug SMILES and protein sequences can support neural binding-affinity prediction \citep{ozturk2018deepdta}. GraphDTA subsequently represented compounds as molecular graphs and used graph neural networks for affinity prediction, while TransformerCPI used attention-based modelling to learn interaction features between compound and protein representations \citep{nguyen2021graphdta,chen2020transformercpi}.
A recurring evaluation question is whether performance obtained when test endpoints are represented in training persists when the drug, target, or both are unseen \citep{pahikkala2015realistic}.

\noindent\textbf{Pretrained molecular and protein representations.}\quad
MoLFormer is a transformer-based molecular language model pretrained on large collections of SMILES strings and designed to capture chemically useful molecular representations \citep{ross2022molformer}. ChemBERTa similarly applies self-supervised transformer pretraining to molecular strings \citep{chithrananda2020chemberta}. For proteins, ESM-2 belongs to a family of large sequence models in which evolutionary and structural information emerges from large-scale protein-language pretraining \citep{lin2023esm2}. Such encoders are increasingly incorporated directly into DTI and DTA pipelines; recent examples combine ChemBERTa or MoLFormer with ESM-2-derived protein representations \citep{bidgoli2026structurefree,jiang2026gramdti}.
We use distinct molecular representations with a common protein encoder and prediction head to test whether relational-support behaviour reproduces across model families.

\noindent\textbf{Generalisation and shortcut-sensitive evaluation.}\quad
Machine-learning systems can achieve strong aggregate performance while relying on predictive cues narrower than the intended generalisation mechanism \citep{geirhos2020shortcut}. Endpoint-disjoint DTI evaluations separate seen from unseen drugs and targets \citep{pahikkala2015realistic}, while DataSAIL shows how similarity-aware biomedical splits can expose performance losses hidden by random or identity-based partitions \citep{joeres2025datasail}. Our analysis instead keeps both endpoints warm and asks how strongly a held-out \emph{relationship} is supported by analogous positive training edges.

\newpage
\section{Relational generalisation stress test}

\subsection{BindingDB interaction task}

We constructed the interaction task from the June 30, 2026 BindingDB release. BindingDB is a public resource of experimentally measured protein--small-molecule binding data, including measurements such as $K_i$ and $\mathrm{IC}_{50}$ \citep{liu2025bindingdb}. Measurements were consolidated at the canonical drug--target-pair level before classification. Pairs with median $K_i$ or $\mathrm{IC}_{50}$ values at or below $10{,}000$~nM were treated as active, values at or above $100{,}000$~nM were treated as inactive, and intermediate measurements were treated as ambiguous. Ambiguous observed pairs were excluded from the negative-sampling universe rather than being treated as non-interactions.

This construction yielded 1,584,215 unique positive interactions. We held out 10\% of positive edges using a fixed random split, leaving 1,425,794 positive interactions for supervised training and 158,421 positive interactions in the holdout. Held-out positives were labelled warm/warm, cold-drug, cold-target, or both-cold according to endpoint presence in $E_{\mathrm{train}}^+$ (both, target only, drug only, or neither, respectively). All graph-derived quantities described below were computed exclusively from $E_{\mathrm{train}}^+$. Evaluation examples, sampled negatives, measured inactive pairs, and ambiguous pairs did not contribute to support scores or graph degrees.

Among held-out positives, 81,358 had both endpoints represented in the positive training graph. After applying the molecular- and protein-input validity rules required by the similarity calculations, the primary warm/warm analysis contained 80,094 held-out positive interactions. These involved 3,663 distinct held-out query targets.

\subsection{Molecular and protein similarity}

For drugs, we used radius-2, 2048-bit Morgan fingerprints with chirality enabled and Tanimoto similarity \citep{rogers2010ecfp}. For two drugs $d$ and $d'$, we denote this similarity by
\begin{equation}
S_D(d,d') \in [0,1].
\end{equation}

For proteins, we used exact full-length global sequence identity. Target sequences were globally aligned in Biotite \citep{kunzmann2018biotite} using Needleman--Wunsch alignment \citep{needleman1970general} with BLOSUM62 substitution scores \citep{henikoff1992blosum}, a gap-opening penalty of $-10$, a gap-extension penalty of $-1$, and penalised terminal gaps. Sequence identity was calculated over the full alignment, including gaps, and is denoted
\begin{equation}
S_T(t,t') \in [0,1].
\end{equation}

This choice favours a conservative full-length notion of target familiarity. As a sensitivity analysis, we also computed coverage-constrained MMseqs2 local sequence similarity \citep{steinegger2017mmseqs2}. For each query target, $M_{T,\mathrm{local}}^{\neq}$ was the maximum MMseqs2-reported sequence identity to a distinct supervised-training target among alignments covering at least 80\% of both sequences; targets with no qualifying reported alignment were assigned zero.

\subsection{Marginal familiarity and relational support}

For a held-out pair $(d,t)$, we first quantify the similarity of each endpoint to \emph{distinct} training entities. Marginal drug familiarity is
\begin{equation}
M_D^{\neq}(d)
=
\max_{\substack{d_i \in D_{\mathrm{train}}\\ d_i\neq d}}
S_D(d,d_i),
\end{equation}
and marginal target familiarity is
\begin{equation}
M_T^{\neq}(t)
=
\max_{\substack{t_i \in T_{\mathrm{train}}\\ t_i\neq t}}
S_T(t,t_i).
\end{equation}
These quantities answer whether a similar drug or protein exists anywhere in the training universe, without requiring those analogues to interact with one another.

\newpage
We next define two forms of same-endpoint support. Same-drug support is
\begin{equation}
R_D(d,t)
=
\max_{\substack{(d,t_i)\in E_{\mathrm{train}}^+\\ t_i\neq t}}
S_T(t,t_i),
\end{equation}
which measures whether the query drug is known to interact with a protein similar to the query target. Same-target support is
\begin{equation}
R_T(d,t)
=
\max_{\substack{(d_i,t)\in E_{\mathrm{train}}^+\\ d_i\neq d}}
S_D(d,d_i),
\end{equation}
which measures whether the query target is known to interact with a drug similar to the query drug.

Our primary quantity, \emph{cross-endpoint relational support}, excludes both exact query endpoints:
\begin{equation}
\label{eq:rx}
R_X(d,t)
=
\max_{\substack{
(d_i,t_i)\in E_{\mathrm{train}}^+\\
d_i\neq d,\;t_i\neq t}}
S_D(d,d_i)\,S_T(t,t_i).
\end{equation}

Thus, $R_X$ is high only when drug and target similarity occur jointly along a positive training edge. It differs fundamentally from the product of marginal similarities: $M_D^{\neq}M_T^{\neq}$ asks whether suitable analogues exist independently, whereas $R_X$ asks whether a corresponding pair of analogues participates in an observed training interaction.

By construction,
\begin{equation}
R_X(d,t)
\leq
M_D^{\neq}(d)\,M_T^{\neq}(t),
\end{equation}
with the additional relations
\begin{equation}
R_D(d,t)\leq M_T^{\neq}(t),
\qquad
R_T(d,t)\leq M_D^{\neq}(d).
\end{equation}

\subsection{Relational-support regimes}

Thresholds for the matched analysis were obtained from a 1,000-query calibration sample of warm/warm positive interactions without using model predictions. The lower and upper tercile thresholds of the resulting $R_X$ distribution were approximately
\begin{equation}
q_{\mathrm{low}}=0.3501,
\qquad
q_{\mathrm{high}}=0.5226.
\end{equation}

We define low-support positives as
\begin{equation}
P_{\mathrm{low}}
=
\{(d,t):R_X(d,t)\leq q_{\mathrm{low}}\},
\end{equation}
and high-support positives as
\begin{equation}
P_{\mathrm{high}}
=
\{(d,t):R_X(d,t)\geq q_{\mathrm{high}}\}.
\end{equation}

Across the complete 80,094-pair warm/warm population, these thresholds yielded 27,213 low-support, 26,692 middle-support, and 26,189 high-support interactions. The observed $R_X$ values ranged from approximately 0.022 to 1.0, with a median of 0.424.

\subsection{Matched relational-support evaluation}

A direct comparison between low- and high-$R_X$ interactions would be difficult to interpret if the groups differed substantially in marginal endpoint familiarity or graph popularity. We therefore constructed matched positive arms using coarsened exact matching \citep{iacus2012cem}.

The primary matching specification (Core-4) balanced low- and high-support positives on
\begin{equation}
M_D^{\neq},\quad
M_T^{\neq},\quad
\log(1+\deg_D^+),\quad
\log(1+\deg_T^+),
\end{equation}
where $\deg_D^+$ and $\deg_T^+$ are positive-training degrees. The balance criterion was an absolute standardised mean difference below 0.10 for each matching variable \citep{nguyen2017smd}. The resulting Core-4 analysis contained 10,212 low-support positives and 10,212 high-support positives.

A stricter sensitivity specification (Core-6) additionally matched on $R_D$ and $R_T$. This produced 1,685 positives per support arm.

Each matched arm was evaluated against the \emph{same} negative set. For Core-4, the shared background contained 10,212 negatives, giving 20,424 examples in each low- and high-support task. Core-6 similarly used a shared set of 1,685 negatives. Thus, paired tasks have identical class prevalence and negative examples; only the positive interactions differ.

\subsection{Negative construction}

The primary predictive task treats unobserved drug--target pairs as unlabelled non-edges rather than experimentally established non-binders. Candidate negatives were excluded if the canonical pair appeared anywhere in the observed active, inactive, or ambiguous task universe. Training negatives were sampled at a 1:1 ratio with model-eligible positive training examples, while evaluation negatives were constructed independently and never contributed to relational-support calculations.

This distinction is important because the absence of a recorded interaction does not establish biological non-binding; unobserved drug--target pairs can contain as-yet-undetected interactions \citep{lan2016pul}.

\subsection{Model representations and prediction head}

We evaluate three representation arms while holding the supervised interaction architecture fixed.

\noindent\textbf{MoLFormer + ESM-2.}\quad
The primary arm represents drugs using frozen MoLFormer embeddings \citep{ross2022molformer} and proteins using frozen ESM-2 embeddings \citep{lin2023esm2}.

\noindent\textbf{ChemBERTa + ESM-2.}\quad
An independent molecular-language-model replication replaces MoLFormer with frozen ChemBERTa representations \citep{chithrananda2020chemberta}, while retaining the same ESM-2 protein representation.

\noindent\textbf{Morgan + ESM-2.}\quad
A conventional molecular baseline represents drugs using the same 2048-bit Morgan fingerprints used by the similarity framework \citep{rogers2010ecfp}, paired with the same ESM-2 protein representation.

The molecular and protein representations are concatenated and passed to an identical multilayer prediction head:
\begin{equation}
D \rightarrow 512 \rightarrow 128 \rightarrow 1,
\end{equation}
with GELU activations and dropout 0.20 after each hidden layer. Models were trained with binary cross-entropy with logits and AdamW using a learning rate of $10^{-3}$, weight decay $10^{-4}$, and an effective batch size of 4096. Training used a maximum of 100 epochs with validation-loss early stopping after three consecutive non-improving epochs. Each representation arm was trained with seeds 0, 1, and 2.

Crucially, the predictors receive only molecular and protein representations. $R_X$, $R_D$, $R_T$, marginal similarities, graph degrees, matching strata, and evaluation-regime labels are never provided as model inputs.

\subsection{Statistical analysis}

\noindent\textbf{Matched relational-support gap.}\quad
We summarise ranking performance using average precision (AP), computed from the precision--recall curve. For each matching specification we define
\begin{equation}
\mathrm{SRG}_X
=
\mathrm{AP}(T_{\mathrm{high}})
-
\mathrm{AP}(T_{\mathrm{low}}),
\end{equation}
where positive values indicate better performance on high-relational-support interactions.

Uncertainty for the model-level $\mathrm{SRG}_X$ estimate is obtained from 2,000 stratified shared-negative bootstrap replicates. In each replicate, the shared negative set is resampled once and used in both support arms and across all three seeds of a representation family. Low- and high-support positives are resampled within their matching strata, and the three seed-specific $\mathrm{SRG}_X$ values are averaged within each bootstrap replicate.

\noindent\textbf{Continuous analysis.}\quad
For every positive warm/warm interaction, the response is positive-class logistic loss computed directly from the model logit $z_i$:
\begin{equation}
L_i=\operatorname{softplus}(-z_i).
\end{equation}

\newpage
We estimate
\begin{align}
L_i
={}&
\beta_0
+\beta_XR_{X,i}
+\beta_DR_{D,i}
+\beta_TR_{T,i}
\nonumber\\
&+f_1(M_{D,i}^{\neq})
+f_2(M_{T,i}^{\neq})
+f_3(\log(1+\deg_{D,i}^{+}))
\nonumber\\
&+f_4(\log(1+\deg_{T,i}^{+}))
+\epsilon_i,
\end{align}
where $R_X$, $R_D$, and $R_T$ remain linear and each nuisance function $f_j$ is a centre-constrained natural cubic spline with four degrees of freedom. Standard errors are clustered jointly by drug and target to account for dependence induced by repeated endpoints \citep{cameron2011multiway}. The coefficient $\beta_X$ is interpreted as an adjusted association between relational support and positive-pair loss, not as a causal effect. For the local-similarity sensitivity analysis, we retained the global-identity term, added a four-degree-of-freedom spline for $M_{T,\mathrm{local}}^{\neq}$, and assessed its balance in the existing Core-4 and Core-6 arms without rematching.

\noindent\textbf{High-confidence false-negative analysis.}\quad
Among the 80,094 true warm/warm positives, we define confidence as $c_i=|z_i|$ and a false-negative sign error as $e_i=\mathbb{I}[z_i<0]$. High-confidence predictions are the top decile of $c_i$ separately for each model and seed. Our primary statistic is
\begin{equation}
\Delta_{\mathrm{HC}}=\mathbb{E}[R_X\mid H=1,e=0]-\mathbb{E}[R_X\mid H=1,e=1],
\end{equation}
where $\Delta_{\mathrm{HC}}>0$ indicates lower relational support among high-confidence false negatives. We also compare the fraction below $q_{\mathrm{low}}$ between groups. Confidence intervals use 2,000 target-cluster bootstrap replicates with the same target resample across seeds and the top-decile threshold recomputed within each replicate. This characterises a rare false-negative tail, not calibration or epistemic uncertainty.

\section{Results}

Training was stable across all nine model/seed combinations. Best validation binary cross-entropy ranged from 0.0913--0.0939 for MoLFormer+ESM-2, 0.1053--0.1126 for ChemBERTa+ESM-2, and 0.0841--0.0851 for Morgan+ESM-2. These values are optimisation diagnostics only; relational-support variables were unavailable during training and checkpoint selection.

\subsection{Warm/warm interactions span a broad relational-support spectrum}

Among 80,094 held-out warm/warm positives, 27,213 fell below the low-support threshold, 26,692 occupied the middle regime, and 26,189 exceeded the high-support threshold. $R_X$ ranged from approximately 0.022 to 1.0 despite every query drug and target being represented in the positive training graph, showing that warm-start status does not uniquely characterise relationship-level support.

\subsection{Matched relational support and predictive performance}

Under Core-4, high-relational-support interactions were ranked more accurately than low-relational-support interactions for every representation family and every seed (Table~\ref{tab:srg}). Mean AP increased from 0.9879 to 0.9964 for MoLFormer+ESM-2, from 0.9849 to 0.9947 for ChemBERTa+ESM-2, and from 0.9912 to 0.9976 for Morgan+ESM-2. The corresponding $\mathrm{SRG}_X$ values were 0.0085 (95\% CI $[0.0078,0.0093]$), 0.0099 ($[0.0091,0.0107]$), and 0.0064 ($[0.0058,0.0070]$), respectively; all 2,000 bootstrap replicates were positive for each family.

\begin{table}[t]
\caption{Matched relational-support results. AP values are seed means. Core-6 additionally matches $R_D$ and $R_T$; brackets give model-level 95\% bootstrap CIs for $\mathrm{SRG}_X$.}
\label{tab:srg}
\centering
\small
\begin{tabular}{lcccc}
\toprule
Representation & AP$_{\mathrm{low}}$ & AP$_{\mathrm{high}}$ & Core-4 $\mathrm{SRG}_X$ & Core-6 $\mathrm{SRG}_X$ \\
\midrule
MoLFormer + ESM-2 & 0.9879 & 0.9964 & 0.0085 $[0.0078,0.0093]$ & 0.0057 $[0.0045,0.0069]$ \\
ChemBERTa + ESM-2 & 0.9849 & 0.9947 & 0.0099 $[0.0091,0.0107]$ & 0.0073 $[0.0062,0.0086]$ \\
Morgan + ESM-2 & 0.9912 & 0.9976 & 0.0064 $[0.0058,0.0070]$ & 0.0039 $[0.0030,0.0050]$ \\
\bottomrule
\end{tabular}
\end{table}

Because both arms have 0.5 prevalence and the same negatives, negative-set composition cannot explain the gap. The effect is modest---less than one AP percentage point---but consistent across seeds and bootstrap resamples. Under Core-6, which additionally balances same-drug and same-target support, the gap attenuated but remained positive for all three families (0.0057, 0.0073, and 0.0039), indicating that endpoint reuse explains part, but not all, of the support dependence.

\subsection{Relational support predicts positive-pair loss continuously}

Across all 80,094 warm/warm positives, higher $R_X$ was associated with lower loss after adjustment for marginal drug and target familiarity, positive-training degree, and same-endpoint support. Model-level coefficients were $\beta_X=-0.1583$ for MoLFormer+ESM-2 (95\% CI $[-0.1893,-0.1273]$), $-0.1933$ for ChemBERTa+ESM-2 ($[-0.2262,-0.1604]$), and $-0.0863$ for Morgan+ESM-2 ($[-0.1155,-0.0571]$). Unadjusted correlations between $R_X$ and loss were similarly negative ($-0.1369$, $-0.1373$, and $-0.1336$). Thus, conditional on the modelled marginal-support variables, increasing relational support is associated with lower loss on true held-out interactions across all three molecular representations.

Qualifying MMseqs2 alignments were found for 85.1\% of the 3,663 query targets, accounting for 93.9\% of interaction rows. The existing arms were balanced on $M_{T,\mathrm{local}}^{\neq}$ (SMD $=0.0128$ for Core-4; $0.0021$ for Core-6). Adding this adjustment left $\beta_X$ essentially unchanged: $-0.1585$ for MoLFormer+ESM-2 (95\% CI $[-0.1894,-0.1275]$), $-0.1939$ for ChemBERTa+ESM-2 ($[-0.2268,-0.1610]$), and $-0.0867$ for Morgan+ESM-2 ($[-0.1158,-0.0576]$). The association therefore persisted after additional adjustment for coverage-constrained local similarity to supervised-training targets.

\subsection{High-confidence false negatives concentrate at low relational support}

High-confidence false-negative sign errors were uncommon: among 8,010 top-decile-confidence warm/warm positives per seed, only 7--22 were placed on the non-binder side of the decision boundary. Nevertheless, $\Delta_{\mathrm{HC}}$ was 0.3689 for MoLFormer+ESM-2 (95\% CI $[0.3334,0.4049]$), 0.3634 for ChemBERTa+ESM-2 ($[0.3208,0.4078]$), and 0.3671 for Morgan+ESM-2 ($[0.3336,0.4010]$). The low-support fraction among these errors exceeded that among high-confidence correct predictions by 0.708 ($[0.641,0.771]$), 0.727 ($[0.660,0.792]$), and 0.727 ($[0.664,0.780]$), respectively. Across seeds, the three families identified 31, 26, and 13 unique high-confidence false-negative pairs spanning 31, 26, and 12 targets and 31, 26, and 13 drugs; no target contributed more than one pair for MoLFormer or ChemBERTa, or two for Morgan. Median $R_X$ was 0.137, 0.138, and 0.137, and every unique pair lay below $q_{\mathrm{low}}=0.3501$. Thus, low support was not synonymous with failure, but the rare high-confidence false negatives were uniformly located in the low-support regime.

\section{Failure analysis and implications}

The issue is not direct label leakage: the exact positive edge is held out. Warm-start instead establishes endpoint reuse without establishing relationship novelty, so two warm/warm queries can differ substantially in whether analogous positive interactions surround them. Matched AP gaps persisted under Core-6, although attenuated; the loss association persisted after local target-similarity adjustment. Rare high-confidence false negatives were concentrated at low $R_X$ across distinct drugs and targets.

These findings do not make biochemical similarity an illegitimate shortcut: structural similarity and sequence homology encode genuine biological regularities \citep{ibragimova2025activitycliffs,wass2009bindingsites}. Nor does association with $R_X$ establish mechanistic memorisation. The models never receive $R_X$ or graph topology as inputs, and our analysis does not identify an internal mechanism responsible for support dependence. The title therefore frames the evaluation question rather than a causal conclusion.

Warm/cold endpoint splits and relational-support analyses answer complementary questions: the former tests transfer to unseen entities, whereas the latter tests familiar entities when analogous training relationships are weak. Reporting both can reveal whether a strong warm-start score is broadly distributed or concentrated in well-supported neighbourhoods; the same distinction may also matter in other relational biological prediction tasks.

\section{Limitations}

Relational support is observational: matching and regression reduce measured differences in marginal familiarity but do not make $R_X$ causal. The small AP gaps were measured on one BindingDB split, using a common protein encoder and prediction head; practical screening benefit was not established. Maximum-neighbour support may be sensitive to isolated noisy edges, and screening-scale runtime was not measured. $R_X$ also depends on the chosen similarity functions; although the continuous association persisted after additional MMseqs2 local target-similarity adjustment, other representations may define different neighbourhoods. BindingDB aggregates heterogeneous assays and sources \citep{liu2025bindingdb}, so our conclusions concern this task construction rather than all biochemical interaction prediction. Primary negatives are unobserved pairs rather than established non-binders, although known inactive and ambiguous observations are excluded from sampling. ``Cold'' and ``warm'' refer to the supervised DTI graph, not external pretraining exposure. Finally, the high-confidence result concerns only 7--22 false negatives per seed, while the target-cold and both-cold holdouts are too small for comparably powered inference.

\section{Conclusion}

Conventional warm-start DTI evaluation establishes endpoint familiarity but not relationship familiarity. Across all three representation families, high-$R_X$ positives achieved modestly but consistently higher matched AP; higher $R_X$ was associated with lower adjusted loss across the full warm/warm population even after local target-similarity adjustment; and rare high-confidence false negatives had mean $R_X$ approximately 0.36--0.37 below high-confidence correct predictions, with every unique error pair below the low-support cutoff. \emph{A held-out edge is not necessarily a held-out relationship}; biological interaction benchmarks should therefore report relationship-level support alongside conventional endpoint novelty, particularly when models are used to prioritise candidate interactions in sparsely supported regions of drug--target space.

\bibliographystyle{vancouver-doi}
\bibliography{references}

\section*{Large Language Model Usage Statement}
Large language models (LLMs) were used as assistive tools for language editing, manuscript organisation, and debugging and formatting support. LLMs were not used to generate experimental results. All analyses were executed by the authors, and all scientific claims, citations, interpretations, and final manuscript text were reviewed and verified by the authors.
\end{document}